\documentclass[10pt]{article}

\usepackage[T1]{fontenc}
\usepackage[utf8]{inputenc}
\usepackage[margin=1.2in]{geometry}
\usepackage{lmodern}
\usepackage{textcomp}
\usepackage{microtype}
\usepackage{amsmath,amssymb,amsthm}
\usepackage{array,booktabs}
\usepackage{tikz}
\usetikzlibrary{arrows.meta,positioning}
\usepackage{listings}
\usepackage{framed}
\usepackage{caption}
\usepackage[numbers,sort&compress]{natbib}
\usepackage{url}
\usepackage[hidelinks]{hyperref}
\hypersetup{pdftitle={FormalTraffic: Formalizing the Fundamentals of Traffic Flow Theory},
  pdfauthor={Wissam Kontar}}

\newtheorem{theorem}{Theorem}
\theoremstyle{definition}
\newtheorem{definition}{Definition}

\lstdefinelanguage{lean}{
  morekeywords={structure,def,theorem,example,import,noncomputable,where,fun,by,with},
  sensitive=true, morecomment=[l]{--}}
\newcommand{\lnote}[1]{\hfill{\normalfont\itshape\footnotesize #1}}

\DeclareUrlCommand\lean{\urlstyle{tt}}

\definecolor{shadecolor}{RGB}{233,238,246}
\newenvironment{agent}
  {\setlength{\FrameSep}{5pt}\begin{shaded*}\noindent\textsc{AI agent.}\enspace\ignorespaces}
  {\end{shaded*}}

\newenvironment{question}
  {\setlength{\FrameSep}{5pt}\begin{framed}\noindent\textsc{Request.}\enspace\ignorespaces}
  {\end{framed}}
\newenvironment{leancheck}
  {\setlength{\FrameSep}{5pt}\begin{framed}\noindent\textsc{Lean.}\enspace\ignorespaces}
  {\end{framed}}

\makeatletter
\renewcommand\paragraph{\@startsection{paragraph}{4}{\z@}%
  {1.6ex \@plus .5ex \@minus .2ex}{-1em}{\normalfont\normalsize\bfseries}}
\makeatother

\title{FormalTraffic: Formalizing the\\ Fundamentals of Traffic Flow Theory}
\author{Wissam Kontar\\[2pt]
  {\normalsize Department of Civil and Environmental Engineering, University of
  Nebraska--Lincoln}}
\date{\vspace{-1.5em}}
\usepackage{placeins}
\usepackage{longtable}
\usepackage{needspace}
\usepackage{etoolbox}
\BeforeBeginEnvironment{lstlisting}{\Needspace{8\baselineskip}}
\begin{document}
\maketitle

\begin{abstract}
\noindent Traffic flow theory is a cumulative effort of scientific discovery, in which past theory is the fundamental building block of what follows it. Scientific discovery as a whole is moving from open-ended reasoning to formal mathematical reasoning, with proofs checked by machines. A theory-driven science can take part in this change, and expand with it, only if its scientific blocks are stated in a form that a machine can check. It is thus the intention of this work to transform the fundamentals of traffic flow theory into such a form. FormalTraffic is a library written in the Lean~4 proof assistant. Each concept is defined as the literature defines it, with the conditions it must satisfy. The paper introduces the framework at large, describes the library, and shows in an example how it can be leveraged for knowledge discovery assisted by AI agents. 
\end{abstract}

\noindent\textbf{Keywords:} Traffic Flow Theory; Formal Verification

\section{Introduction}
\label{sec:intro}

Traffic flow theory is a cumulative scientific endeavor in which each generation of models is built directly upon the definitions and relations established by its predecessors. One can easily see why this is the case when noting how the properties of fundamental diagrams came to be: a collective body of knowledge that builds from the kinematic physics of movement, through pairwise car-following models, up to the aggregate relations among flow, density, and speed \citep{greenshields1935,lighthill1955,richards1956,newell2002}. Many of the scientific breakthroughs in the field have followed this organized structure of theory and empirical observation, collectively built together to establish what we know about transportation science and how traffic behaves.

This cumulative character, while a strength, also creates a growing need for precision as the field continues to expand. We have seen a glimpse of how the manner in which science builds upon itself is changing. A case in point is the recent breakthrough proof of the Riemann hypothesis, which was reached through a collaboration between a mathematician and an AI system \citep{alpoge2026} and independently verified in Lean \citep{leanrh2026}. It is but a testament to what can be achieved when the organization of science follows a structure that can build upon itself. As a whole, scientific discovery is moving from open-ended reasoning toward formal mathematical reasoning, whose proofs can be checked by machines. In such reasoning, a program called a proof assistant checks every step of an argument against a library of formal definitions. Mathematics has such a library \citep{mathlib2020}, the physical sciences have begun to build theirs \citep{toobysmith2025,bobbin2024}, and AI agents already compose formalized physical mechanisms into new designs and check each claimed behavior in Lean \citep{marom2026formalgen}. A theory-driven science such as transportation can take part in this change, and expand with it, only if its scientific blocks are stated in a form that a machine can check. Traffic flow theory is not yet stated in such a form. What is missing is not the theory but a statement of it that a machine can check.

It is thus the intention of this work to transform the fundamentals of traffic flow theory into such a form. To our knowledge, this is the first effort to do so. By placing these foundations in a machine-checkable form, the work preserves the cumulative structure of transportation science, while making it possible to build upon it more reliably. Indeed, this work is by and large a call for a community effort in preserving and developing this knowledge base, which could aid scientific discovery in transportation at a scale perhaps not seen before.

FormalTraffic is a library written in the Lean~4 proof assistant \citep{moura2021}. Our
objectives are (i) to state each concept as the literature defines it, with the conditions it
must satisfy; and
(ii) to prove from each definition the results that the literature derives from the concept,
which tests the definition. A researcher can then state a new model or a new claim in the terms
of the library, and Lean checks its proof against what is already there.

\section{Library Structure}
\label{sec:method}

The library consists of definitions and theorems. A definition states a concept of traffic flow
theory. A theorem states a result, with a proof that Lean has checked.

\paragraph{Definitions.}
A definition enters the library when it meets three requirements.
\begin{enumerate}
\setlength{\itemsep}{2pt}\setlength{\parskip}{0pt}
\item[(i)] It is the definition that the literature uses. If the concept comes from a known
  paper, the definition names that paper. If the literature has more than one convention, we
  choose one and say which.
\item[(ii)] It states the physical conditions that the concept must satisfy. Lean rejects
  anything that violates one of them. Any further condition is stated in words with the definition, or in
  the results that need it.
\item[(iii)] Known results about the concept are proved from it. If a known result cannot be proved,
  the definition is wrong or incomplete, and we correct it or say what it does not cover.
\end{enumerate}

\paragraph{Relations.}
Some relations hold for all traffic, because they follow from the definitions. An example is
$q = kv$. The library proves such a relation as a theorem. Other relations describe how
drivers behave, for example car-following rules. They
hold for some traffic and not for other traffic, so the library does not take them as true. It
gives each one a name and calls it a hypothesis. A theorem that uses a hypothesis must say so.
Every theorem therefore shows the assumptions about behavior on which it rests.

\paragraph{What Lean checks.}
Lean checks that every theorem follows from the definitions and from the hypotheses that the
theorem states. Lean cannot check that a definition means what traffic researchers mean by the
concept. Lean would accept a definition that departs from the literature, and the theorems built
on it would not describe traffic.
Whether a definition is right is for traffic researchers to judge. Each definition in the library therefore opens with a plain description of its traffic meaning, so
that a reader can compare it with the literature. We treat every definition as open to
correction, and we ask readers to report any that they find wrong.

\subsection{The Lean Framework}
\label{sec:lean}

Lean~4 \citep{moura2021} is a proof assistant: a program that checks mathematical proofs. A user
writes a definition or a theorem in the language of Lean, and gives a proof with each theorem.
Lean checks every step of the proof. If a step does not follow, Lean rejects the proof and
reports where it fails. Mathlib \citep{mathlib2020} is a library of mathematics that the Lean
community has written and checked in the same way. FormalTraffic takes from Mathlib the real numbers,
derivatives and integrals, and adds the concepts of traffic flow theory.

The library is written with three kinds of entry. Listing~\ref{lst:state} shows one of each, for the
first concept of the library, the traffic state. The code is on the left. The notes on the right are
ours, and they give its meaning in the notation of traffic flow theory.

\begin{itemize}
  \item A \lean{structure} defines a concept together with the conditions it must satisfy. A traffic
state has a density $k$ and a flow $q$, with three conditions: the density is not negative, the
flow is not negative, and an empty road carries no flow. Lean accepts a traffic state only with a
proof of each condition.
\item A \lean{def} defines a new quantity from existing ones. Here it defines the mean speed,
$v = q/k$, and \mbox{\texttt{(s :\ TrafficState)}} says that it is the speed of a given traffic state
$s$. The word \lean{noncomputable} tells Lean that the definition is a formula and not a program to run.
It has no meaning for traffic. A \lean{def} can also state a property that some traffic has and other
traffic does not, such as being in equilibrium (marked \lean{Prop} in later listings). A hypothesis about
driver behavior is written in this way.
\item A \lean{theorem} is a statement with its proof. Here the statement is that $q = kv$ for every
traffic state, and the lines after \lean{by} are its proof. The proof takes two cases. On an empty
road both sides are zero. Otherwise $v = q/k$, so $kv = q$.
\end{itemize}

\begin{lstlisting}[caption={The traffic state, its mean speed, and the relation $q = kv$ in Lean.}, label=lst:state]
structure TrafficState where(*@\lnote{a traffic state $(k, q)$}@*)
  density : ℝ(*@\lnote{density $k$}@*)
  flow : ℝ(*@\lnote{flow $q$}@*)
  density_nonneg : 0 ≤ density(*@\lnote{$k \ge 0$}@*)
  flow_nonneg : 0 ≤ flow(*@\lnote{$q \ge 0$}@*)
  flow_eq_zero_of_density_eq_zero : density = 0 → flow = 0(*@\lnote{$k = 0 \Rightarrow q = 0$}@*)

noncomputable def TrafficState.speed (s : TrafficState) : ℝ :=(*@\lnote{mean speed}@*)
  s.flow / s.density(*@\lnote{$v = q/k$}@*)

theorem TrafficState.flow_eq_density_mul_speed (s : TrafficState) :
    s.flow = s.density * s.speed := by(*@\lnote{$q = kv$}@*)
  rcases eq_or_ne s.density 0 with h | h(*@\lnote{two cases: $k = 0$ or $k \ne 0$}@*)
  · simp [h, s.flow_eq_zero_of_density_eq_zero h](*@\lnote{$k = 0$: both sides are $0$}@*)
  · rw [TrafficState.speed, mul_div_cancel₀ _ h](*@\lnote{$k \ne 0$: $k \cdot q/k = q$}@*)
\end{lstlisting}

\section{The FormalTraffic Library}
\label{sec:library}

\begin{figure}[!htbp]
\centering
\begin{tikzpicture}[x=1mm, y=1mm, >={Stealth[length=4pt,width=3.2pt]},
  layer/.style={draw, line width=0.4pt, align=center, inner sep=2pt, minimum height=9.5mm,
                text width=36.6mm, font=\footnotesize},
  uses/.style={->, line width=0.4pt},
  what/.style={font=\scriptsize\itshape, inner sep=1.5pt, align=center}]
\node[layer] (L2) at (19,37.5)   {2. Conservation\\ {\scriptsize count $N(x,t)$; shock speed}};
\node[layer] (L6) at (76.5,37.5) {6. Kinematic wave model\\ {\scriptsize minimum principle}};
\node[layer] (L1) at (19,19.5)   {1. Traffic states\\ {\scriptsize $k$, $q$, $v$, spacing, headway}};
\node[layer] (L4) at (76.5,19.5) {4. Fundamental diagram\\ {\scriptsize capacity, demand, supply}};
\node[layer] (L5) at (134,19.5)  {5. Specific diagrams\\ {\scriptsize Greenshields; triangular}};
\node[layer] (L3) at (19,0)    {3. Measurement\\ {\scriptsize generalized $q$, $k$ and $v$}};
\node[layer, text width=31mm] (L8) at (61,0)    {8. Queueing\\ {\scriptsize queue length, delay}};
\node[layer] (L9) at (104,0)   {9. Cell transmission model\\ {\scriptsize boundary flow; cell update}};
\node[layer, text width=23mm] (L7) at (140.6,0) {7. Car following\\ {\scriptsize Newell's rule}};
\draw[uses] (L1) -- node[what, right] {density and flow} (L2);
\draw[uses] (L1) -- node[what, right] {state of a region} (L3);
\draw[uses] (L1) -- node[what, above] {equilibrium\\ state} (L4);
\draw[uses] (L2) -- node[what, above] {cumulative\\ count} (L6);
\draw[uses] (L2.north) -- ++(0,4) -| node[what, above, pos=0.25] {shock speed} (L5.north -| 146,0);
\draw[uses] (L4) -- node[what, above] {general\\ definition} (L5);
\draw[uses] (L4) -- node[what, right] {equilibrium flow} (L6);
\draw[uses] (L5.north -| 124,0) |- node[what, above, pos=0.75] {wave speeds} (L6.east);
\draw[uses] (L4.south -| 90,0) -- node[what, left] {demand and supply} (L9.north -| 90,0);
\draw[uses] (L5.south -| 119,0) -- node[what, left] {wave\\ speeds} (L9.north -| 119,0);
\draw[uses] (L5.south -| 140.6,0) -- node[what, left] {congested\\ branch} (L7.north -| 140.6,0);
\end{tikzpicture}
\caption{Organization of the library. An arrow from one layer to another means that the second
uses definitions or theorems of the first. The label names the concept or the result that makes
the link. The direct links from layer 1 to layers 5 and 6 are not drawn. Layer 8 uses no other
layer.}
\label{fig:layers}
\end{figure}
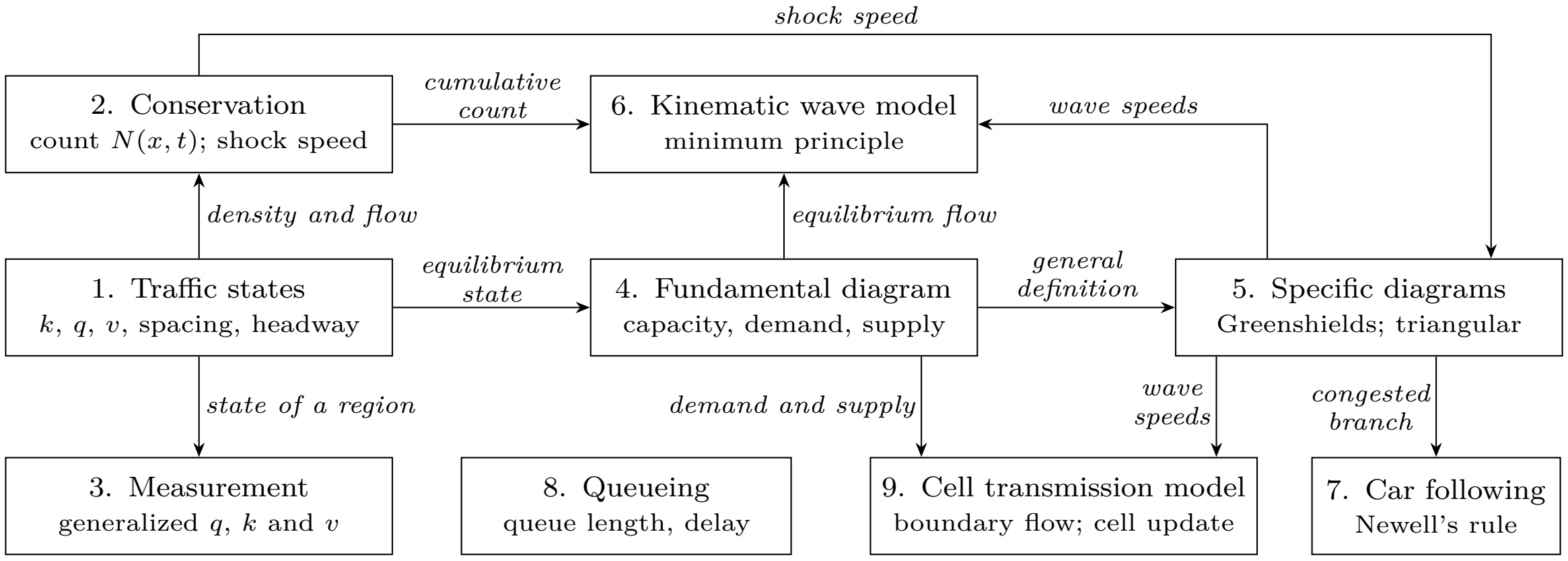

At the current stage, FormalTraffic constitutes a library of 60 definitions of traffic flow theory
concepts and 114 theorems, organized across nine layers, as seen in Table~\ref{tab:contents}. It is very
important to acknowledge here that connecting traffic flow theory, given its established and
entrenched history, is quite difficult. We therefore organize the library by its fundamental
first-principle properties, which build upon each other. Yet this is by no means the entirety of
the connections or concepts possible. In fact, each of these layers can hold other concepts from
the literature that we have not represented here. Figure~\ref{fig:layers} shows the current
connections in the library and what each layer takes from or provides to another. Together, the
layers state basic concepts of the deterministic theory of a single homogeneous road and of a queue at
a bottleneck. The library has no stochastic or probabilistic models.

Most of the theorems are known results with short proofs, and they serve to test the definitions. The
kinematic wave model \citep{lighthill1955,richards1956} is one example of what a layer holds. The layer
states the model, for a concave diagram, by the minimum principle of \citet{newell1993} and
\citet{daganzo2005}. The cumulative count $N(x,t)$ is the number of vehicles that have passed $x$
by time $t$. The count at an earlier point $(y,s)$, plus the most vehicles that can pass an observer who
travels from there to $(x,t)$, is an upper bound on $N(x,t)$. The model takes $N(x,t)$ as the least of
these bounds. On a triangular diagram, the library proves that uniform traffic in an equilibrium state is a
solution. It also proves that the lower envelope of the counts of two such states, the smaller of the two at
every point, is a solution. If one state is in free flow and the other is congested, this envelope is the
back of a queue: a shock with the free-flow state upstream.

Conservation of vehicles has its own layer, directly after the traffic states. The library proves there
that the shock speed between two states of different density is the one speed at which no vehicle is
gained or lost at the interface. For the cell transmission model, it proves that the number of vehicles
in a stretch of cells changes in one time step only by the vehicles that enter and leave at its two ends.

{\small\setlength{\tabcolsep}{5pt}
\begin{longtable}{@{}rl>{\raggedright\arraybackslash}p{7.4cm}rr@{}}
\caption{Contents of the FormalTraffic library. Five further definitions that the theorems use are
not counted.}
\label{tab:contents} \\
\toprule
 & Layer & Concepts & Definitions & Theorems \\
\midrule
\endfirsthead
\multicolumn{5}{@{}l}{\textsc{Table}~\ref{tab:contents} (continued)} \\[2pt]
\toprule
 & Layer & Concepts & Definitions & Theorems \\
\midrule
\endhead
\endfoot
\endlastfoot
1 & Traffic states & density, flow, mean speed, spacing, gap, headway & 5 & 6 \\
2 & Conservation & cumulative count with its flow and density, conservation equation, shock speed & 5 & 7 \\
3 & Measurement & generalized flow, density and speed in a time--space region; time-mean and space-mean speed & 7 & 4 \\
4 & Fundamental diagram & equilibrium flow and state, capacity, critical density, regimes, free-flow and wave speeds, demand, supply & 13 & 17 \\
5 & Specific diagrams & Greenshields diagram; triangular diagram & 9 & 45 \\
6 & Kinematic wave model & relative capacity, differential form and minimum principle of the model & 3 & 12 \\
7 & Car following & trajectory, speed, spacing, gap, Newell's rule & 8 & 6 \\
8 & Queueing & arrival and departure curves, queue length, delay, total delay, point queue & 7 & 9 \\
9 & Cell transmission model & cell grid, boundary flow, cell update & 3 & 8 \\
\midrule
 & Total & & 60 & 114 \\
\bottomrule
\end{longtable}}

\FloatBarrier
\subsection{Examples of Modeling}
\label{sec:examples}

We give two examples, the fundamental diagram and Newell's car-following model. Each has the same
three parts: the concept as the literature states it, its Lean code, and the result that the
library proves from it.

\subsubsection{The fundamental diagram}

\paragraph{In the literature.}
The fundamental diagram relates flow to density in stationary, homogeneous traffic,
$q = Q(k)$ \citep{greenshields1935,lighthill1955}. The forms with a finite jam density, such as
the parabola of Greenshields and the triangular diagram, share a few properties. The flow is zero
on an empty road and at the jam density, it is nonnegative in between, and it is bounded.
Definition~\ref{def:fd} asks for these properties and nothing more.

\begin{definition}
\label{def:fd}
A \emph{fundamental diagram} is a function $Q$, the equilibrium flow, and a jam density
$k_j > 0$, such that $Q(0) = Q(k_j) = 0$ and $Q$ is nonnegative and bounded on $[0, k_j]$. Its
\emph{capacity} $q_{\max}$ is the least upper bound of $Q$ on $[0, k_j]$. A traffic state
$(k, q)$ is an \emph{equilibrium state} of the diagram if $k \le k_j$ and $q = Q(k)$.
\end{definition}

The definition does not require $Q$ to be continuous, so it admits a diagram whose flow jumps down at
the onset of congestion, a simple picture of the capacity drop. On such a diagram the flow can come close to
the capacity without reaching it. This is why the capacity is a least upper bound. For a continuous diagram
it is the maximum flow.

\paragraph{In Lean.}
Listing~\ref{lst:fd} gives the code. Each of the five conditions of Definition~\ref{def:fd} is one line.
A curve can be used as a fundamental diagram only after a proof that it meets them. The library gives
this proof for the parabola of Greenshields and for the triangular diagram.

\begin{lstlisting}[caption={Definition~\ref{def:fd} in Lean.}, label=lst:fd]
structure FundamentalDiagram where(*@\lnote{a fundamental diagram}@*)
  flow : ℝ → ℝ(*@\lnote{equilibrium flow $Q(k)$}@*)
  jamDensity : ℝ(*@\lnote{jam density $k_j$}@*)
  jamDensity_pos : 0 < jamDensity(*@\lnote{$k_j > 0$}@*)
  flow_nonneg : ∀ k, 0 ≤ k → k ≤ jamDensity → 0 ≤ flow k(*@\lnote{$Q \ge 0$ on $[0, k_j]$}@*)
  flow_zero : flow 0 = 0(*@\lnote{$Q(0) = 0$}@*)
  flow_jamDensity : flow jamDensity = 0(*@\lnote{$Q(k_j) = 0$}@*)
  flow_bounded : ∃ M, ∀ k, 0 ≤ k → k ≤ jamDensity → flow k ≤ M(*@\lnote{$Q$ bounded on $[0, k_j]$}@*)

noncomputable def FundamentalDiagram.capacity (F : FundamentalDiagram) : ℝ :=(*@\lnote{capacity $q_{\max}$}@*)
  sSup (F.flow '' Set.Icc 0 F.jamDensity)(*@\lnote{least upper bound of $Q$ on $[0, k_j]$}@*)

def TrafficState.IsEquilibrium (s : TrafficState) (F : FundamentalDiagram) : Prop :=(*@\lnote{equilibrium state}@*)
  s.density ≤ F.jamDensity ∧ s.flow = F.flow s.density(*@\lnote{$k \le k_j$ and $q = Q(k)$}@*)
\end{lstlisting}

\paragraph{What the library proves.}
\begin{theorem}
\label{thm:capacity}
On a fundamental diagram, $Q(k) \le q_{\max}$ for every density $k$ with
$0 \le k \le k_j$.\footnote{In the library: \lean{FundamentalDiagram.flow_le_capacity}.}
\end{theorem}
\noindent This is what a traffic researcher expects of a capacity, and the proof is short. The flows on
the diagram are bounded, so they have a least upper bound, and no flow exceeds it. The theorem is a test
of the definition: without the condition that $Q$ is bounded, it could not be proved. It follows that
traffic in an equilibrium state never carries more than the capacity, $q \le q_{\max}$.

\subsubsection{Newell's car-following model}

\paragraph{In the literature.}
In the simplified car-following model of \citet{newell2002}, a driver in congested traffic
follows the trajectory of the leader, translated by a time displacement $\tau$ and a space
displacement $d$ (his Eq.~1). The space displacement $d$ is the jam spacing: the spacing at zero
speed on Newell's linear relation between spacing and speed (his Fig.~2). If the leader travels faster than
the desired speed $v_f$ of the driver, the driver travels at $v_f$, which Newell states in words. As is usual, we write the two cases as a minimum. For identical
drivers in steady congested traffic, the model gives the congested branch of a triangular diagram (his
Eq.~4). The model describes
behavior, so the library states it as a named hypothesis on two trajectories.

\begin{definition}
\label{def:newell}
Let $x_{n-1}(t)$ and $x_n(t)$ be the positions of a leader and of its follower at time $t$, and let
$v_f$, $\tau$ and $d$ be positive. The follower \emph{obeys Newell's rule} if, for all $t$,
\begin{equation}
x_n(t + \tau) = \min \{\, x_n(t) + v_f \tau,\; x_{n-1}(t) - d \,\}.
\label{eq:newell}
\end{equation}
Its \emph{equilibrium spacing} at speed $v$ is $s = d + \tau v$.
\end{definition}

\paragraph{In Lean.}
Listing~\ref{lst:newell} gives the code. The parameters of the model are $v_f$, $\tau$ and $d$, all
positive. The trajectory $x(t)$ of a vehicle never decreases, because vehicles do not travel backward.
Newell's rule is a property that a follower and its leader may or may not have, so a theorem that needs it
must say so.

\begin{lstlisting}[caption={Newell's rule (Definition~\ref{def:newell}) and the equilibrium spacing $d + \tau v$ in Lean.}, label=lst:newell]
structure Newell where(*@\lnote{Newell's model}@*)
  freeFlowSpeed : ℝ(*@\lnote{desired speed $v_f$}@*)
  timeShift : ℝ(*@\lnote{time displacement $\tau$}@*)
  jamSpacing : ℝ(*@\lnote{jam spacing $d$}@*)
  freeFlowSpeed_pos : 0 < freeFlowSpeed(*@\lnote{$v_f > 0$}@*)
  timeShift_pos : 0 < timeShift(*@\lnote{$\tau > 0$}@*)
  jamSpacing_pos : 0 < jamSpacing(*@\lnote{$d > 0$}@*)

def Newell.IsFollower (P : Newell) (follower leader : Trajectory) : Prop :=(*@\lnote{follower $n$ obeys the rule}@*)
  ∀ t, follower.position (t + P.timeShift) =(*@\lnote{Eq.~\ref{eq:newell}, for all $t$}@*)
    min (follower.position t + P.freeFlowSpeed * P.timeShift) (leader.position t - P.jamSpacing)

def Newell.equilibriumSpacing (P : Newell) (v : ℝ) : ℝ :=(*@\lnote{equilibrium spacing}@*)
  P.jamSpacing + P.timeShift * v(*@\lnote{$s = d + \tau v$}@*)
\end{lstlisting}

\paragraph{What the library proves.}
\begin{theorem}
\label{thm:steady}
Let the leader travel at a constant speed $v$ with $0 \le v \le v_f$. A follower that travels at
the same speed at the spacing $s = d + \tau v$ obeys Newell's rule. Conversely, if $v < v_f$, a follower that travels at
the same speed and obeys Newell's rule is at this spacing. With density $k = 1/s$ and flow
$q = kv$, traffic at this spacing satisfies $q = w (k_j - k)$, where $w = d/\tau$ and
$k_j = 1/d$.\footnote{In the library: \lean{Newell.isFollower_uniform}, \lean{Newell.spacing_uniform},
\lean{Newell.spacing_of_isFollower_uniform} and
\lean{Newell.flow_eq_congestedBranch}.}
\end{theorem}
\noindent In steady traffic below the desired speed, the rule for one driver therefore gives the congested
branch of a triangular diagram with wave speed $w$ and jam density $k_j$.

\subsection{Dependence among Results}
\label{sec:dependence}

The results of the library are built on one another. A definition uses earlier definitions, and a proof
uses earlier definitions and theorems. We say that a theorem rests on every definition and theorem of the
library that it uses, directly or through others. Results of Mathlib are not counted.

\begin{figure}[!htbp]
\centering
\begin{tikzpicture}[x=1mm, y=1mm, font=\footnotesize, >={Stealth[length=4pt,width=3.2pt]},
  bl/.style={draw, line width=0.4pt, align=center, inner sep=3pt, text width=35mm,
             minimum height=9mm},
  uses/.style={->, line width=0.4pt}]
\node[bl] (FD) at (42,0) {Fundamental diagram\\ {\scriptsize 4 definitions, 5 theorems}};
\node[bl] (TRI) at (20.5,12.5) {Triangular diagram\\ {\scriptsize 5 definitions, 11 theorems}};
\node[bl] (CTM) at (63.5,12.5) {Cell transmission model\\ {\scriptsize 3 definitions}};
\node[bl, fill=black!10, line width=0.9pt, text width=52mm] (TOP) at (42,25)
  {Theorem: free-flow traffic moves\\ one cell downstream per time step};
\draw[uses] (FD) -- (TRI);
\draw[uses] (FD) -- (CTM);
\draw[uses] (TRI) -- (TOP);
\draw[uses] (CTM) -- (TOP);
\node[font=\footnotesize] at (42,-9) {(a)};
\end{tikzpicture}\hfill
\begin{tikzpicture}[x=0.15cm, y=0.62cm, font=\scriptsize]
\foreach \name/\d/\tot [count=\i] in {4. Fundamental diagram/4/9, 5. Specific diagrams/5/16,
  9. Cell transmission model/3/3} {
  \node[anchor=east, inner sep=2pt] at (0,-\i) {\name};
  \fill[black!22] (0,-\i-0.23) rectangle (\tot,-\i+0.23);
  \fill[black!62] (0,-\i-0.23) rectangle (\d,-\i+0.23);
  \node[anchor=west, inner sep=2pt] at (\tot,-\i) {$\tot$};
}
\draw[line width=0.4pt] (0,-0.45) -- (0,-3.55);
\fill[black!62] (-2,-4.25) rectangle (0,-3.95);
\node[anchor=west, inner sep=2pt] at (0,-4.1) {definitions};
\fill[black!22] (10,-4.25) rectangle (12,-3.95);
\node[anchor=west, inner sep=2pt] at (12,-4.1) {theorems};
\node[font=\footnotesize] at (0,-5.75) {(b)};
\end{tikzpicture}
\caption{(a) The theorem of the example: on a triangular diagram with
$\Delta x = v_f \Delta t$, the cell transmission model moves traffic one cell downstream per time
step when every cell is in free flow. Below it are the three blocks on which it rests. An arrow
points from a block to what is built on it. (b) The 28 definitions and theorems on which the
theorem rests, by layer of the library (Table~\ref{tab:contents}), as extracted from Lean.}
\label{fig:rests}
\end{figure}
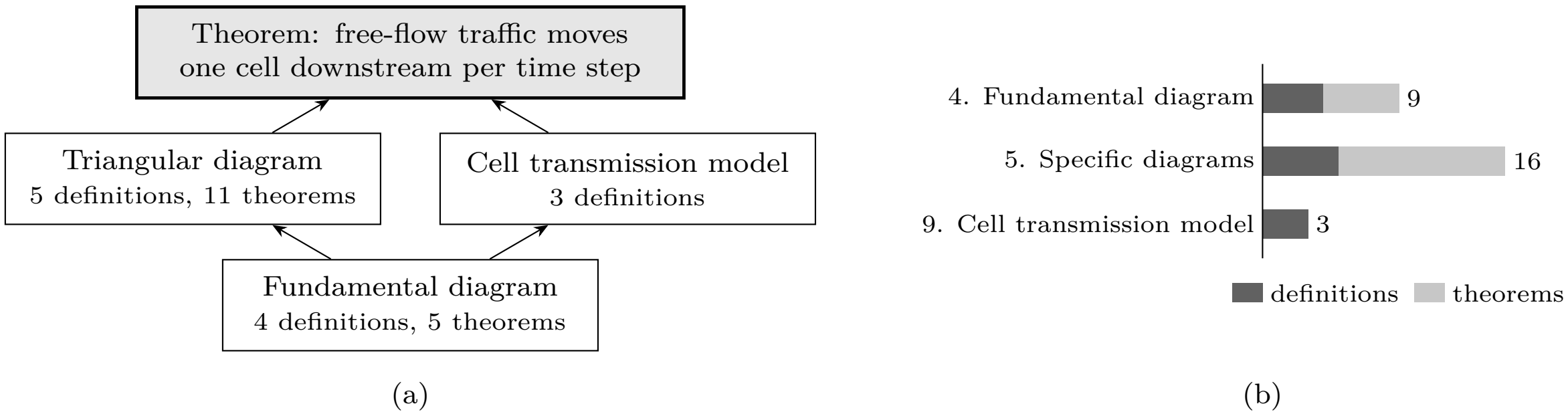

\paragraph{An example.}
Take a result on the cell transmission model \citep{daganzo1994}. The road has a triangular diagram,
$Q(k) = \min\{v_f k,\, w (k_j - k)\}$, which reaches its capacity $q_{\max}$ at the critical density $k_c$.
It is divided into cells of length $\Delta x = v_f \Delta t$, the distance that a vehicle covers at the
free-flow speed $v_f$ in one time step $\Delta t$. Let $k_i$ be the density of cell $i$, with cell $i - 1$
upstream of cell $i$. If every cell is in free flow, $0 \le k_i \le k_c$ for all $i$, then after one time
step each cell has the density that the cell upstream of it had.\footnote{In the library:
\lean{Triangular.cellStep_of_freeFlow}.} Figure~\ref{fig:rests}a shows this theorem at the top and the
three blocks on which it rests.

The cell transmission model brings its definitions. The flow into cell $i$ is
$y_i = \min\{D(k_{i-1}), S(k_i)\}$ \citep{lebacque1996}. On the fundamental diagram, the demand $D(k)$ is the
largest flow at densities up to $k$, the most that the upstream cell can send. The supply $S(k)$ is the
largest flow at densities from $k$ to $k_j$, the most that the downstream cell can receive. After one time
step, the density of cell $i$ is $k_i + (\Delta t/\Delta x)(y_i - y_{i+1})$.

The triangular diagram brings two theorems. In free flow, the demand is $D(k) = v_f k$ and the supply is
$S(k) = q_{\max}$. Since $v_f k_{i-1} \le v_f k_c = q_{\max}$, the demand is the smaller of the two, and
$y_i = v_f k_{i-1}$. In the same way, $y_{i+1} = v_f k_i$. Since $\Delta x = v_f \Delta t$, the density of
cell $i$ after one time step is
\begin{equation*}
k_i + \frac{\Delta t}{\Delta x}\,(v_f k_{i-1} - v_f k_i) = k_{i-1}.
\end{equation*}

The two theorems are not proved again. The proof uses them, and Lean checks that the condition of each,
$0 \le k \le k_c$, is met. They rest in turn on earlier results: the free-flow branch $Q(k) = v_f k$, the
capacity $q_{\max} = v_f k_c$, and two bounds that hold for every fundamental diagram on $[0, k_j]$,
$Q(k) \le D(k)$ and $S(k) \le q_{\max}$. This is why the fundamental diagram is at the bottom of the
figure. The theorem rests on 12 definitions and 16 theorems, 28 in total. Of these, 3 come from the cell
transmission model, 16 from the triangular diagram and 9 from the fundamental diagram, see
Figure~\ref{fig:rests}b. Note that a result that enters the library is
proved once. It is then available to everything built after it.

\section{Scientific Discovery with the Library}
\label{sec:discovery}

The library can also be used to look for new results. We gave its two files and Lean to an AI agent
(Claude Opus~5.5, Anthropic) and asked for a result that the library does not contain. The agent did
not use the web, but it knew related results from its training and reported them. The request and the
agent's statement of the result are printed as written, and dots mark what we left out. We made the request
in two separate sessions. Lean accepted the result of each, and we show one of them.

\begin{question}
``Find one consequence of the library that the library does not state and that a traffic flow
researcher would find worth knowing: something about how traffic behaves, not a restatement of a
definition. [\dots] State it in Lean in terms of the library's definitions, and prove it. [\dots]''
\end{question}

\Needspace{6\baselineskip}
\begin{agent}
``In Newell's car-following model, the order of the drivers in a platoon makes no difference to the
traffic behind it. If the same drivers, who may differ in desired speed, time displacement and jam
spacing, follow the same leader in any other order, the last vehicle of the platoon has the same
trajectory, provided the trips start somewhere (positions bounded below).''
\end{agent}

\Needspace{6\baselineskip}
\begin{leancheck}
Accepted. In the notation of this paper, the theorem is the following.
\begin{theorem}
\label{thm:order}
Let two platoons consist of the same drivers, in any two orders, behind the same leader. Let each
driver obey Newell's rule, Eq.~\ref{eq:newell}, with its own $v_f$, $\tau$ and $d$. If the positions
of the last vehicle are bounded below in both platoons, the last vehicle has the same trajectory in
both.
\end{theorem}
\end{leancheck}

\begin{figure}[!htbp]
\centering
\tikzset{lead/.style={line width=0.4pt, dashed}, car/.style={line width=0.4pt}, last/.style={line width=1.5pt}}
\newcommand{\queuecar}[1]{\draw[line width=0.4pt] (#1,-133) rectangle ++(5,17);}
\newcommand{\queuetruck}[1]{\draw[line width=0.4pt, fill=black!25] (#1,-133) rectangle ++(12,17)
  node[midway, inner sep=0pt, font=\tiny] {truck};}
\newcommand{\orderpanel}[3]{%
\begin{tikzpicture}[x=0.063cm, y=0.0100cm, font=\scriptsize, >={Stealth[length=4pt,width=3.2pt]}]
\draw[->, line width=0.4pt] (0,-50) -- (66,-50) node[below, xshift=-9pt, yshift=-1pt] {time (s)};
\draw[->, line width=0.4pt] (0,-50) -- (0,435) node[above, xshift=10pt] {distance (m)};
\foreach \t in {15,30,45} \draw[line width=0.4pt] (\t,-50) -- (\t,-58) node[below, inner sep=1pt] {\t};
\foreach \x in {0,120,240,360} \draw[line width=0.4pt] (0,\x) -- (-0.8,\x) node[left, inner sep=1pt] {\x};
\draw[line width=2.2pt, black!35] (0,247) -- (39,247) node[pos=0.17, above, black, inner sep=2.5pt] {red};
\begin{scope}\clip (0,-49) rectangle (64,425);
#1
\end{scope}
#3
\draw[line width=0.4pt, dashed] (52,-133) rectangle ++(5,17);
\draw[->, line width=0.4pt] (59,-124.5) -- (66,-124.5);
\node[font=\footnotesize] at (32,-166) {#2};
\end{tikzpicture}}
\orderpanel{%
\draw[lead] (0,0) -- (15,240) -- (39,240) -- (49.5,408);
\draw[car] (0,-14) -- (1.5,-14) -- (22.5,217) -- (24,226) -- (40.5,226) -- (57,407.5);
\draw[car] (0,-21) -- (3,-21) -- (24,210) -- (25.5,219) -- (42,219) -- (60,417);
\draw[car] (0,-28) -- (4.5,-28) -- (25.5,203) -- (27,212) -- (43.5,212) -- (61.5,410);
\draw[car] (0,-35) -- (6,-35) -- (27,196) -- (28.5,205) -- (45,205) -- (63,403);
\draw[last] (0,-42) -- (7.5,-42) -- (28.5,189) -- (30,198) -- (46.5,198) -- (63,379.5);
\node[font=\scriptsize, anchor=west, inner sep=1pt] at (0.4,208) {truck};
\draw[line width=0.3pt] (5,194) -- (14,123);
}{(a) the truck is first}{\queuecar{10}\queuecar{17}\queuecar{24}\queuecar{31}\queuetruck{38}}\hfill\orderpanel{%
\draw[lead] (0,0) -- (15,240) -- (39,240) -- (49.5,408);
\draw[car] (0,-7) -- (1.5,-7) -- (16.5,233) -- (40.5,233) -- (51,401);
\draw[car] (0,-14) -- (3,-14) -- (18,226) -- (42,226) -- (54,418);
\draw[car] (0,-21) -- (4.5,-21) -- (19.5,219) -- (43.5,219) -- (55.5,411);
\draw[car] (0,-28) -- (6,-28) -- (21,212) -- (45,212) -- (57,404);
\draw[last] (0,-42) -- (7.5,-42) -- (28.5,189) -- (30,198) -- (46.5,198) -- (63,379.5);
\node[font=\scriptsize, anchor=west, inner sep=1pt] at (27,80) {truck};
\draw[line width=0.3pt] (27,88) -- (20.3,98);
}{(b) the truck is last}{\queuetruck{10}\queuecar{24}\queuecar{31}\queuecar{38}\queuecar{45}}
\hfill
\begin{tikzpicture}[x=0.063cm, y=0.0323cm, font=\scriptsize, >={Stealth[length=4pt,width=3.2pt]}]
\draw[->, line width=0.4pt] (0,-130) -- (66,-130) node[below, xshift=-9pt, yshift=-1pt] {time (s)};
\draw[->, line width=0.4pt] (0,-130) -- (0,20) node[above, xshift=10pt] {difference (m)};
\foreach \t in {15,30,45} \draw[line width=0.4pt] (\t,-130) -- (\t,-132.5) node[below, inner sep=1pt] {\t};
\foreach \x in {0,-40,-80,-120} \draw[line width=0.4pt] (0,\x) -- (-1.2,\x) node[left, inner sep=1pt] {$\x$};
\draw[car] (0,-7) -- (1.5,-7) -- (16.5,-82) -- (22.5,-16) -- (24,-7) -- (40.5,-7) -- (63,-119.5);
\draw[car] (0,-7) -- (3,-7) -- (18,-82) -- (24,-16) -- (25.5,-7) -- (42,-7) -- (63,-112);
\draw[car] (0,-7) -- (4.5,-7) -- (19.5,-82) -- (25.5,-16) -- (27,-7) -- (43.5,-7) -- (63,-104.5);
\draw[car] (0,-7) -- (6,-7) -- (21,-82) -- (27,-16) -- (28.5,-7) -- (45,-7) -- (63,-97);
\draw[last] (0,0) -- (63,0);
\node[above, inner sep=2.5pt] at (33,0) {last vehicle};
\node at (23,-104) [right, inner sep=2pt] {places 1 to 4};
\node[font=\footnotesize] at (32,-154) {(c) position in (a) minus (b)};
\end{tikzpicture}
\caption{The same five vehicles, one truck and four cars, in two orders. The strip under (a) and (b) shows
the queue at the start. The vehicles leave a signal and stop at a red light behind the same leader
(dashed), whose rear stands at $x = 0$ and then at $x = 240$~m. The last vehicle (bold line) is a car in
(a) and the truck in (b), and its position is the same. Panel (c) compares the vehicles that hold the same
place in the two orders. Computed from Eq.~\ref{eq:newell} at steps of $\tau = 1.5$~s and joined by straight
lines, with $v_f = 16$~m/s and $d = 7$~m for a car, and $v_f = 11$~m/s and $d = 14$~m for the truck.}
\label{fig:order}
\end{figure}
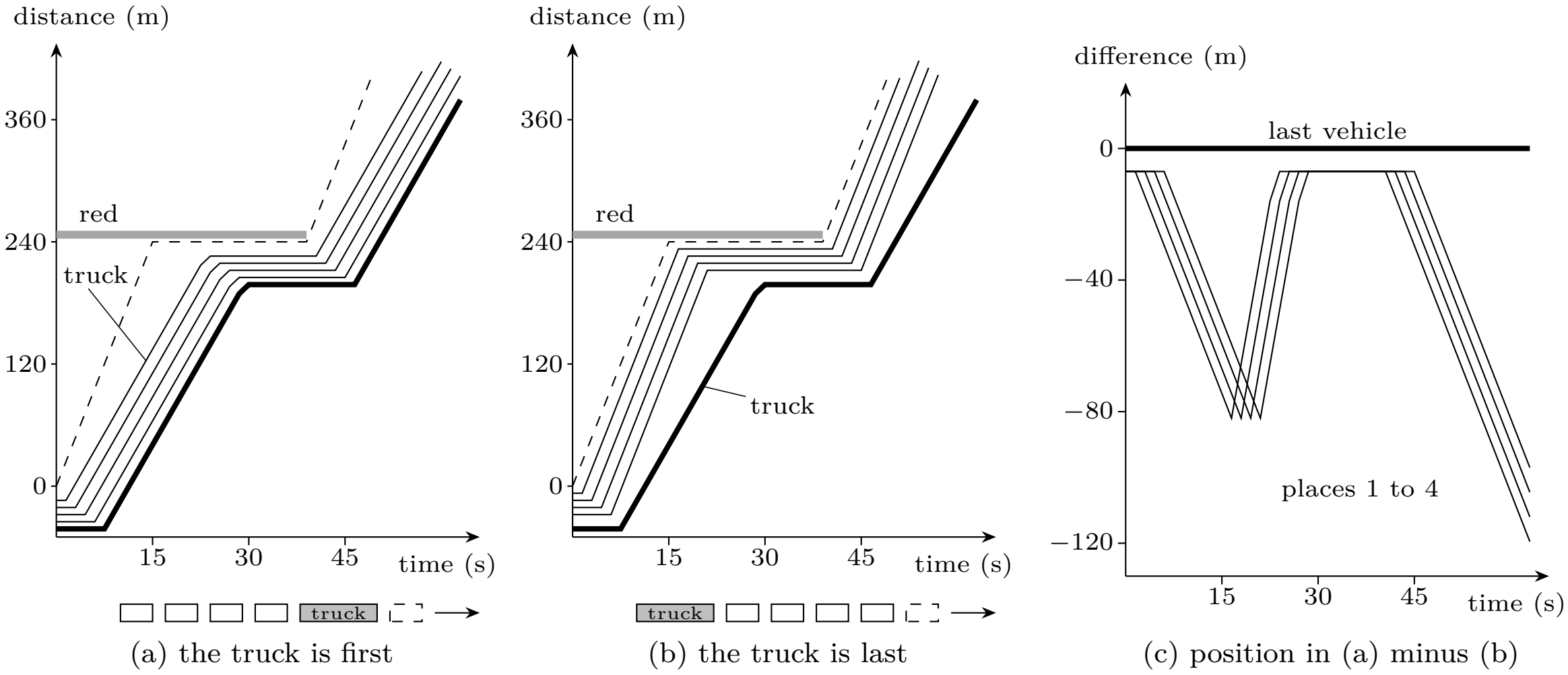

\noindent Eq.~\ref{eq:newell} holds at all past times, so in effect the condition on the positions means
that the platoon comes out of a standing queue, as at a signal. If vehicles arrive with spare gaps, the order
can matter. Figure~\ref{fig:order} shows a queue with one truck. At the head of the platoon the truck holds
up the cars behind it. At the tail it lets them run ahead, and a gap opens in front of it. The last vehicle
has the same trajectory in both cases. The reason is that each driver is displaced in time and space from the
vehicle ahead: by $\tau$ and $d$ while following, and by further time steps $\tau$ at the desired speed
while driving freely. These displacements belong to the driver and not to the place in the platoon. Along the
platoon they add up, and the last vehicle takes the sum that leaves it farthest back. A sum does not depend
on the order of its terms. Positions are measured at the rear of each vehicle, so that $d$ includes the
driver's own vehicle. The proof is
in the folder \lean{examples} of the repository.
For congested traffic this result was known \citep{newell2002,chiabaut2010}. The rule puts no limit on
acceleration, so real traffic may differ.

\section{Building on the Library}
\label{sec:building}

FormalTraffic is open source, and it is meant to be corrected and extended by the community. It
is written in Lean~4 with Mathlib, in two files. \lean{FormalTraffic.lean}
holds the definitions. \lean{FormalTraffic/Theorems.lean} holds the theorems and five further definitions that they
use. Each file has one section for each layer of Table~\ref{tab:contents}. Every theorem has a complete proof, and the library adds no
axiom, that is, no statement accepted without proof.

A researcher can correct a definition, prove a new theorem
about the concepts that are there, add a concept to a layer (another fundamental diagram, another
car-following model), or add a layer (networks with merges and diverges, stochastic traffic). A new layer builds on the earlier ones and changes nothing in them. Each contribution is checked
twice. Lean checks every proof. A traffic researcher then compares each new definition with its
source in the literature, because Lean cannot make that comparison.

\paragraph{Limitations.}
Lean certifies
the mathematics. It does not certify that a definition says what the literature means, or that a
theorem describes traffic. Traffic flow theory is sensitive on both counts. It rests on empirical
observation, and each relation that describes behavior holds under conditions: a regime of traffic, a kind of
road, a range of densities, a way of measuring. A statement can be proved in Lean and still be
wrong about traffic, because a condition was left out in the translation or because a hypothesis
does not hold on the road. An AI agent with Lean can therefore produce mathematics that is correct and that gives no insight into
traffic. The example of Section~\ref{sec:discovery} shows what Lean certifies and what it does not.
Theorem~\ref{thm:order} is proved for every platoon that comes out of a standing queue and whose drivers
obey Newell's rule. Only
measurements can show for which vehicles it holds on the road. The translation of the literature into definitions, and the reading of a theorem as a
statement about traffic, therefore remain the work of traffic researchers, and what a theorem
means on the road must be tested with data.\\

\noindent The library itself is a beginning. It covers deterministic traffic only, and many parts of the
theory are still to be added. We release FormalTraffic to be corrected and extended, and we hope that other
researchers will be motivated to join this work.

\paragraph{Code availability.}
The library is available on GitHub: \url{https://github.com/wissamkontar/FormalTraffic}.
This paper describes version 1.0.

\paragraph{Use of AI.}
The author conceived the library, wrote its first version, and directed its development. 
An AI agent (Claude, Anthropic) produced the analysis of Section 4, and was used to write, debug and correct
the Lean code over many iterations. The author is responsible for the content.

\newpage
\bibliographystyle{unsrtnat}
\bibliography{references}

\end{document}